\pdfoutput=1
\documentclass[conference,letterpaper,10pt]{IEEEtran}
\usepackage[T1]{fontenc}
\usepackage{amsmath,amssymb}
\usepackage{graphicx}
\usepackage{booktabs}
\usepackage{microtype}
\usepackage{cite}
\usepackage[hidelinks]{hyperref}
\hypersetup{pdftitle={ForceDuplex: Full-Duplex Force-Aware Robot Agents that Listen, Feel and Revise While Acting},
  pdfauthor={Wangyu Sun, Shuai Li, Yuhua Zheng, Naimeng Cang, Suoquan Wu, Yihong Zhao}}
\newcommand{\FdPrimaryN}{432}
\newcommand{\FdPrimaryK}{48}
\newcommand{\FdBaseSuccess}{389/432}
\newcommand{\FdBaseRate}{90.0\%}
\newcommand{\FdBaseDelta}{40.7}
\newcommand{\FdBaseInterval}{[37.7, 43.8]}
\newcommand{\FdBaseJam}{48/48}
\newcommand{\FdBaseHeadP}{56.66}
\newcommand{\FdStressRuns}{17,280}
\newcommand{\FdHz}{125}
\newcommand{\FdTick}{8}
\newcommand{\FdWrenchSamples}{64}
\newcommand{\FdWatch}{350}
\newcommand{\FdBlend}{40}
\newcommand{\FdRetract}{15}
\newcommand{\FdThreshold}{2}
\newcommand{\FdJitter}{80--150}
\newcommand{\FdStressDelta}{18.1}
\newcommand{\FdStressDeltaCI}{[16.0, 20.0]}
\newcommand{\FdWifiStops}{1020}
\newcommand{\FdContactRevoke}{3.0}
\newcommand{\FdContactBrake}{11.0}

\newcommand{\FdPrimaryTable}{%
\begin{table*}[t]
\centering
\caption{Paired ForceDuplex ablations in MuJoCo. All planned trials contribute to success rates.}
\label{tab:fd-v63-paired}
\small
\setlength{\tabcolsep}{4pt}
\begin{tabular*}{0.97\linewidth}{@{\extracolsep{\fill}}lrcrrrrrr@{}}
\toprule
Policy & \multicolumn{2}{c}{Success (\%)} & TTFM & Revoke & \multicolumn{2}{c}{Peak force (N)} & Jam & Novel \\
\cmidrule(lr){2-3}\cmidrule(lr){6-7}
 & Rate & 95\% CI & (ms) & (ms) & P95 & Max & (\%) & (\%) \\
\midrule
V5.2 fixed & 20.4 & [17.1, 23.8] & 86.1 & 6.0 & 15.22 & 15.77 & 0.0 & 0.0 \\
V6.0 DSL half & 38.9 & [36.3, 41.4] & 72.7 & 2422.0 & 15.46 & 20.65 & 0.0 & 33.3 \\
V6.0 DSL full & 72.5 & [69.9, 75.0] & 72.8 & 4.0 & 15.55 & 21.37 & 0.0 & 33.3 \\
V6.1 free 6D & 49.5 & [47.2, 51.9] & 59.3 & 4.0 & 15.41 & 25.26 & 0.0 & 29.2 \\
V6.1 admittance & 49.3 & [46.1, 52.5] & 59.4 & 4.0 & 11.96 & 25.26 & 0.0 & 29.2 \\
\midrule
V6.3 HICS & 90.0 & [88.7, 91.4] & 59.5 & 4.0 & 11.96 & 25.26 & 100.0 & 29.2 \\
\bottomrule
\end{tabular*}\par\smallskip
\begin{minipage}{0.97\linewidth}\footnotesize
Each policy runs 432 trials in nine equal strata. Jam and novel each use 48 trials.
Intervals use 10,000 stratified paired cluster bootstrap resamples.
TTFM is host time to the first 1 mm of simulated motion. Revoke uses the simulation clock over 96 edits.
Both are medians with missed events at $+\infty$ (NR if unreached).
Force uses the highest 1 ms force norm per trial, including overload stops.
Novel items are named geometric surrogates held out from pointer training.
\end{minipage}
\end{table*}
}

\newcommand{\para}[1]{\smallskip\noindent\textbf{#1}\quad}
\begin{document}
\title{ForceDuplex: Full-Duplex Force-Aware Robot\\Agents that Listen, Feel and Revise While Acting}
\author{\IEEEauthorblockN{Wangyu Sun\textsuperscript{1}, Shuai Li, Yuhua Zheng, Naimeng Cang, Suoquan Wu, and Yihong Zhao}
\IEEEauthorblockA{\textsuperscript{1}Hangzhou Institute for Advanced Study, University of Chinese Academy of Sciences\\
sunwangyu25@mails.ucas.ac.cn}}
\maketitle

\begin{abstract}
Today's robot foundation-model agents are \emph{half-duplex}: they observe,
think, then act, so a new instruction or unexpected contact must wait for
the current action or inference to finish. We introduce \emph{ForceDuplex},
a full-duplex robot-use agent that keeps listening, seeing and feeling
\emph{while} moving, revising its physical commitments mid-motion and
mid-contact. ForceDuplex rests on four ideas. (i)~A \emph{semantic--physical
contract} of versioned, leased and revocable commitments lets a slow
vision-language model (VLM) steer a fast local controller without blocking
it. (ii)~\emph{In-generation interleaving} injects new language and contact
evidence into an unfinished decoding of the same VLM context, so a later
correction can apply before an earlier one finishes. (iii)~\emph{Compile-once,
point-anywhere actions}: a warm-up pass compiles the live scene into a
variable-size action-embedding set, and a 2.6\,MB force-gated pointer head
selects among abstract, scene-instantiated actions without a fixed action
vocabulary. (iv)~\emph{Bidirectional certificates}: a white-box hybrid
contact solver returns stall and infeasibility certificates that wake the
VLM for retreat, re-observation and re-entry. Revisions are expressed as
\emph{goal patches} with explicit scope inheritance, enabling language to
query object-owned force history (``go back to where it was lighter''). In
paired MuJoCo ablations over \FdPrimaryN{} tasks, full ForceDuplex completes
\FdBaseRate{} versus 38.9\% for a half-duplex agent and 49.3\% for an
admittance baseline, recovers \FdBaseJam{} jammed insertions, revokes in
4\,ms median instead of 2.4\,s, and executes 96/96 mid-motion edits. The
pointer head reaches 97.8\% zero-shot accuracy on held-out objects and
phrasings at 58\,ms P95 on one RTX~4090. A physical UR5 deployment with
wrist force sensing and a native 125\,Hz loop completes open-vocabulary
pick-and-place of an unseen object onto an unseen platform.
\end{abstract}

\section{Introduction}
Humans do not stop moving to listen. A person carrying a part toward a
tray can be told ``no, the other one'' and bend the trajectory without
putting the part down; a person wiping a surface can be told ``softer'' and
reduce pressure on the next stroke; a person whose peg catches on a hole
rim feels the jam, backs off and looks again. Each case requires three
streams---speech, vision and touch---to update a \emph{single} ongoing
intention while the body keeps acting.

Robot foundation models have made large strides in mapping language and
images to actions~\cite{rt2,openvla,pi0,cap}, and real-time chunking
overlaps inference with execution~\cite{rtc}. Yet the dominant interaction
pattern remains \emph{half-duplex}. An instruction is consumed, an action
chunk or program is produced, and new language is queued to the next
boundary. Contact is handled either inside a black-box policy or by a fixed
low-level reflex that cannot tell the language model \emph{why} it stopped.
Spoken-dialogue models such as Moshi~\cite{moshi} show that full-duplex
interaction is a qualitatively different regime for conversation. We argue
the same is true for physical agents, and that the missing piece is not a
larger model but an \emph{interface}: a precise contract describing what the
slow model may promise, how long that promise lives, who may revoke it, and
how the physical layer reports back.

ForceDuplex is such an interface together with the models that use it. Our
contributions are:
\begin{enumerate}
\item \textbf{Full-duplex robot-use agents.} We formulate listen-while-acting
manipulation as a contract between a streaming VLM and a local controller.
Every commitment carries a version, a lease and a scope; any newer version
atomically invalidates outstanding commitments \emph{and} outstanding
inference, and a lease can never be renewed by the passage of time alone
(Sec.~\ref{sec:contract}).
\item \textbf{In-generation interleaving.} New utterances and contact
summaries enter the \emph{same} key--value context while a previous
response is still being decoded. A later revision may finish first and
win by revision order, instead of waiting for, or discarding, the earlier
one (Sec.~\ref{sec:interleave}).
\item \textbf{Goal patches with scope inheritance.} The model never emits a
task-phase sequence. It emits short patches to a goal state, and an
explicit scope-transition operator decides what is inherited, cleared or
rebound. Language can query object-owned force history, \emph{e.g.}\ return
to the region with the lowest past load (Sec.~\ref{sec:patch}).
\item \textbf{Compile-once, point-anywhere actions.} A warm-up compiles the
live table into a variable-size action-embedding matrix; a force-gated
implicit pointer head trained on \emph{abstract} actions then binds to
whatever the scene offers, giving zero-shot generalization to unseen
objects and phrasings with no fixed action vocabulary (Sec.~\ref{sec:pointer}).
\item \textbf{Bidirectional semantic--physical certificates.} A white-box
hybrid contact solver returns stall, infeasibility and state-limit
certificates that drive retreat, re-observation, recompilation and
re-entry, closing the loop from touch back to language
(Sec.~\ref{sec:cert}).
\item \textbf{Evidence across three levels}: paired large-scale simulation
ablations and stress tests, an in-generation interleaving study with
speech input, and a physical UR5 deployment with open-vocabulary
pick-and-place of unseen objects (Sec.~\ref{sec:exp}).
\end{enumerate}

\begin{figure*}[!t]
\centering
\includegraphics[width=0.98\textwidth]{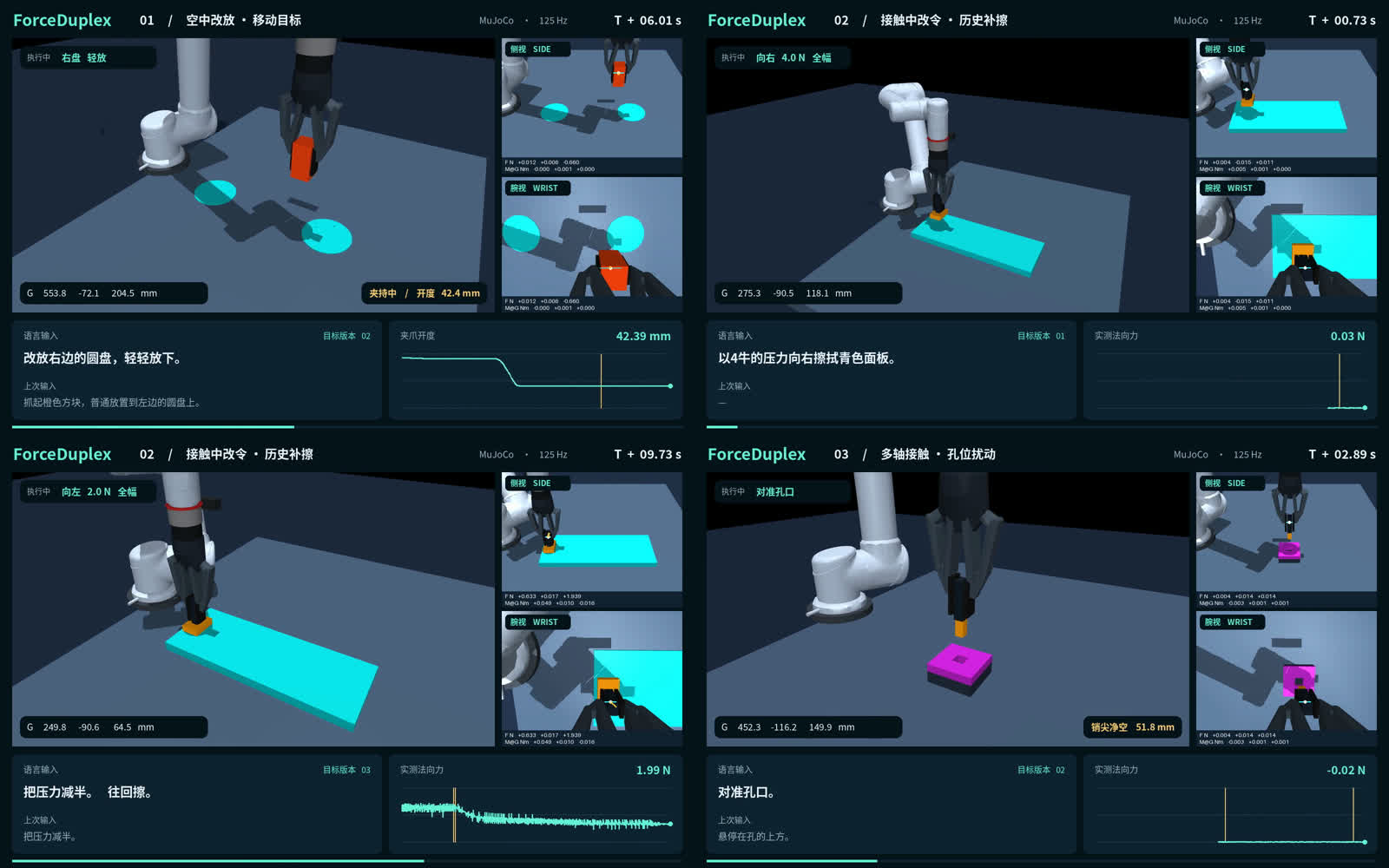}
\caption{ForceDuplex revising its intention \emph{while} acting (MuJoCo,
125\,Hz, frozen VLM, live side and wrist views with force overlays).
Top left: while carrying the block toward the left disc, the user says
``change to the right disc, place it gently''; the goal is patched in flight
(version~02) and the gripper continues without stopping. Top right: wiping
with 4\,N. Bottom left: ``halve the pressure'' and then ``wipe back'' are
injected into the same unfinished decoding; the later instruction is
applied within the active context and the measured normal force drops to
2\,N while the stroke reverses. Bottom right: multi-axis insertion with a
displaced fixture handled by the white-box hybrid contact solver.}
\label{fig:teaser}
\end{figure*}

\section{Related Work}
\para{Vision-language-action models.} RT-2~\cite{rt2}, OpenVLA~\cite{openvla}
and $\pi_0$~\cite{pi0} map images and text to actions; Diffusion
Policy~\cite{diffpolicy} and flow-based heads generate continuous chunks.
Code as Policies~\cite{cap} composes perception and control primitives.
These systems are trained or prompted per episode and treat a new
instruction as a new episode. ForceDuplex instead keeps one live intention
and edits it, and its pointer head scores a \emph{scene-instantiated} set of
actions, following the pointer principle of indexing variable inputs~\cite{pointer}
rather than decoding into a fixed vocabulary.

\para{Latency and asynchronous execution.} Real-time chunking~\cite{rtc}
overlaps inference with execution so that a robot does not freeze while
thinking. This addresses \emph{continuity}; ForceDuplex addresses
\emph{validity}: which pending outputs remain admissible after intent
changes, and how a controller can be steered and revoked mid-contact.

\para{Full-duplex interaction.} Moshi~\cite{moshi} demonstrated full-duplex
spoken dialogue with simultaneous listening and speaking. We transfer the
notion to embodied action, where the ``speech'' is a physical commitment
with inertia, contact and safety constraints, and where revocation must be
enforced by the device rather than by the model.

\para{Contact control.} Hybrid position/force control~\cite{hybrid} and
impedance control~\cite{hogan} assign different objectives to different
task directions. ForceDuplex does not replace them; it lets a language
agent commission a contact controller, receive white-box certificates from
it, and decide what to do next.

\section{The ForceDuplex Contract}
\label{sec:contract}
\para{Three clocks.} ForceDuplex separates the \emph{semantic} clock of the
VLM (tens to hundreds of ms per response), the \emph{perception} clock of
cameras (25--40\,ms) and the \emph{control} clock of the station
(\FdTick\,ms, \FdHz\,Hz). No clock waits for a slower one.

\para{Commitments.} Each output of the semantic process is an
\texttt{ActionProposal} $p=(v,a,m,g,\gamma,s,\ell)$ with version $v$,
action identity $a$, mode $m\in\{\text{free-6D},\text{contact},\text{gripper}\}$,
6-D target $g$, grip $\gamma$, speed $s$ and lease $\ell$. The station
admits $p$ only if $v$ equals the current version and the lease, measured
from the exposure time of the observation that produced $p$, has not
expired. A renewal must carry a newer observation; a control tick alone
cannot extend a commitment. Every user utterance increments $v$, which
(a)~invalidates all older proposals at the station, (b)~cancels outstanding
inference tickets and (c)~switches the model memory to a fresh session key
so that stale context cannot leak into the new intention.

\para{Station feedback.} At \FdHz\,Hz the station returns
\texttt{StationFeedback} with the active version and mode, pose, grip,
compensated wrench, handover reason, solver status, compliance offset,
virtual energy storage and peak force. This stream feeds both the
policy (as observation) and the certificate logic (Sec.~\ref{sec:cert}).

\para{Physical floor.} A single native writer drives the arm over RTDE to
a resident controller script. Protection belongs only to the explicit model
decision, the human operator and native hard guards: force and moment
limits, speed limits, workspace bounds and a \FdWatch\,ms true-link-loss
watchdog. We deliberately add no vision- or model-timeout stops above this
floor: the agent's semantics, not ad-hoc gates, decide when to pause.

\section{In-Generation Interleaving}
\label{sec:interleave}
A full-duplex agent must accept input while the model is still producing
output. ForceDuplex keeps one frozen MiniCPM-o~4.5 backbone~\cite{minicpm}
with a bounded attention cache (system prefix retained, older blocks evicted
from 4096 toward 2600 tokens). During open-vocabulary grounding the decoder
exposes insertion points after the 1st, 7th and 12th token; a new frame,
utterance or contact summary can be appended there, and the decoder
continues in the same context. Each interpretation is tagged
$d_i=(u_i,r_i,s_i,k_i,v_i,\Delta C_i,H_i)$---utterance, revision, source
order, the last completed physical tick, the version read, the goal delta
and the frozen evidence query. Revisions win by revision number, not by
arrival time, so a short correction injected after the first field of a
longer instruction can complete inside the active cache and be applied
first. Grounding caches are isolated from the policy cache, and a
replay of the cached context reproduces the live top-5 field ranking with
cosine similarity 0.99994. Text or streaming speech (on-device ASR) can be
the input channel.

\section{Goal Patches with Scope Inheritance}
\label{sec:patch}
ForceDuplex does not ask the VLM for an action sequence. Each response is
a \emph{patch} of one to four atoms over a typed goal state $C$:
\begin{equation*}
\begin{aligned}
\texttt{patch} &= \texttt{atom}\;(\texttt{SP atom})^{0..3},\\
\texttt{atom}  &= \texttt{field}\,\texttt{DIGIT}^{1..3}\;|\;\texttt{-}\,\texttt{field}\;|\;\texttt{op},
\end{aligned}
\end{equation*}
with fields for entity, reference frame, path relation, region, direction,
speed, load, axis, grip, history query and placement style, and operators
such as \texttt{min}, \texttt{max}, \texttt{reverse}, \texttt{half},
\texttt{lighter}, \texttt{slower}, \texttt{resume}. Field indices are
interpreted only against the candidate table of the current request, and
each first letter is a single constrained token, so decoding is short and
unambiguous. The goal is updated by
\begin{equation}
C_i=\Pi_{F_{\le k}}\!\left[\Phi_{d_i,H_i}\big(\mathcal R_{S_{i-1}\to S_i}(C_{i-1})\big)\right],
\label{eq:patch}
\end{equation}
where $S=(E,K,\text{relation})$ is the scope, $\mathcal R$ decides what
survives a scope change, $\Phi$ applies the local delta using frozen
evidence $H_i$, and $\Pi_{F_{\le k}}$ projects onto physical facts measured
up to tick $k$ (\emph{e.g.}\ an object already grasped stays grasped). Changing
only direction keeps the region and load; redirecting during a carry keeps
the measured grasp and rebuilds the remaining path; switching objects clears
loads and contact axes. Because the state retains object-owned force
history, the patch \texttt{Q min} selects the past region with the lowest
mean load and binds it to the current geometry. Bounded geometric
resolvers turn $C$ into piecewise Hermite references, wiping into a
tangent plus normal-force objective, and insertion into a hybrid solver
task.

\section{Compile-Once, Point-Anywhere Actions}
\label{sec:pointer}
\para{Warm-up compilation.} Before execution a warm-up pass grounds the
table with the VLM on both views, back-projects wrist RGB-D, estimates a
principal axis per object and emits a \texttt{SceneActionSpace}: objects
with anchors (pre-grasp, grasp, pre-place, support, insertion entry) and a
typed candidate table of actions (relative motion, gripper, 6-D reach,
contact placement, insertion, retreat). Each action is embedded from its
object name, verb description and geometry into
$E\in\mathbb R^{K\times 400}$, with $K$ changing per scene (6--28 in our data).
This happens once per scene; it is the only place where open vocabulary
enters.

\para{Implicit pointer head.} At run time a query
$q_t\in\mathbb R^{384}$ is formed from the backbone state, lexical
features, proprioception and a force encoder over the last
\FdWrenchSamples\ six-axis samples (dilated temporal convolutions with
rates 1, 4, 16, gated by $0.5+\sigma(g(h_t))$). Two read-outs score the
candidates: a scaled bilinear product $q_t^\top W e_k/\sqrt{384}$ and a
single masked cross-attention pointer. The selected action also receives a
bounded 6-D residual ($\pm3$\,mm, $\pm30$\,mrad), a handover probability
and an abort probability. Because the head scores rows of $E$ rather than
fixed classes, it is trained on \emph{abstract} actions and binds at run
time to whatever objects the warm-up found. The head has 0.57--0.65\,M
trainable parameters (2.3--2.6\,MB).

\FdPrimaryTable

\section{Bidirectional Semantic--Physical Certificates}
\label{sec:cert}
Near contact, control passes from free-space 6-D servoing to a local
hybrid solver (HICS) running natively at \FdHz\,Hz. Handover triggers on a
geometric envelope (15\,mm, 5$^\circ$) or an early reaction above
\FdThreshold\,N, with a \FdBlend\,ms bumpless blend initialized from the
measured pose, velocity and tared wrench. The solver uses coupled 6-DoF
admittance, force/position subspaces, planar collision constraints and a
virtual energy bound, and reports a step status. We deliberately avoid
multi-point contact prediction under unknown friction.

The key mechanism is the \emph{return path}. When the solver certifies
\texttt{infeasible} or \texttt{state\_limit}, or axial progress stalls under
persistent opposition, the station revokes the proposal, brakes, retreats
\FdRetract\,mm, and injects a \emph{contact-blocked certificate} into the
streaming context. The agent re-observes the fixture, recompiles the action
set and re-enters. Language and touch thus share one channel: a user edit
and a jam certificate are both version events, but an edit replaces the
intent while a certificate preserves it and asks for new evidence.

\section{Experiments}
\label{sec:exp}
We evaluate at three levels: (A) large-scale paired simulation of complete
configurations, (B) an in-generation interleaving study with a frozen
backbone and live rendering, and (C) a physical UR5 deployment. All
inference runs on one RTX~4090 (BF16).

\subsection{Paired ablation of six agent configurations (MuJoCo)}
Each configuration runs the same \FdPrimaryN\ inputs in nine strata of
\FdPrimaryK: open pick-and-place, held-out objects, occlusion with pushed
targets, edits in free space, edits in contact, soft placement, small- and
large-offset insertion, and jam recovery. Configurations are: V5.2 fixed
state machine; SceneDSL half duplex; SceneDSL full duplex; pointer head with
free 6-D motion; pointer head with a simple admittance baseline; and full
ForceDuplex (pointer + HICS + certificates). Intervals use 10,000
stratified paired cluster bootstrap resamples~\cite{bootstrap}.

\begin{figure*}[!t]
\centering
\includegraphics[width=0.98\textwidth]{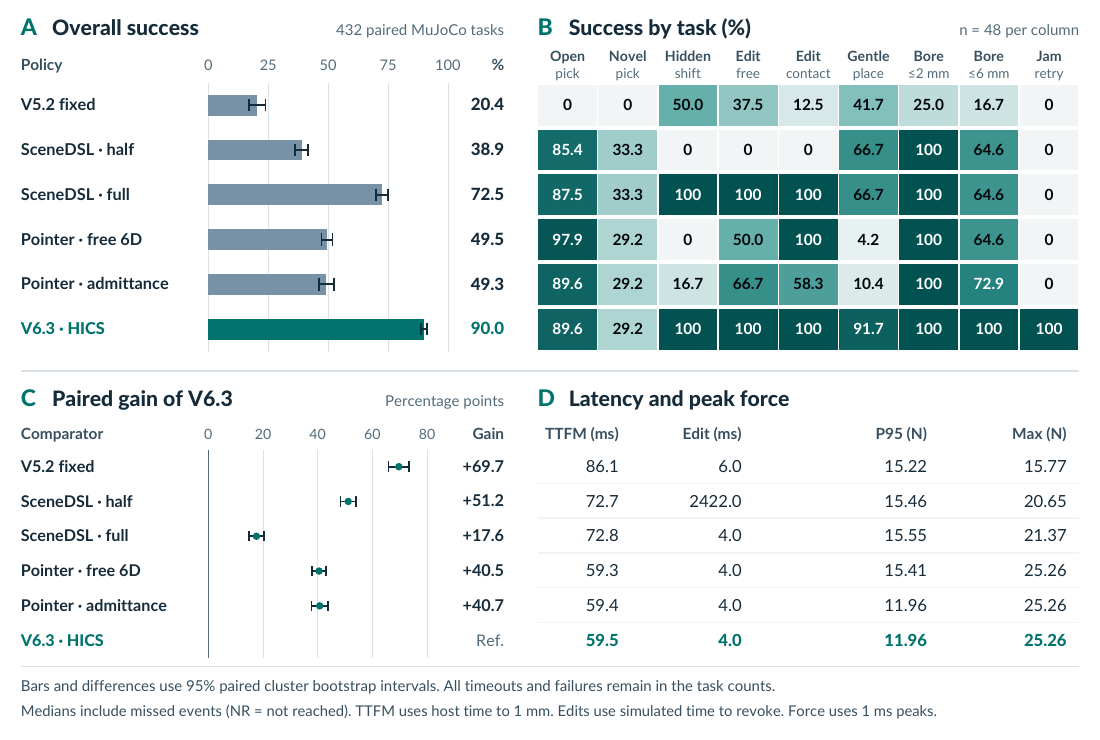}
\caption{Primary paired ablation in MuJoCo. Each task column shares inputs
across configurations; the right panel shows paired completion gains of
full ForceDuplex.}
\label{fig:ablation}
\end{figure*}

Table~\ref{tab:fd-v63-paired} and Fig.~\ref{fig:ablation} summarize the
results. \textbf{Full duplex matters most}: with identical scene language,
full duplex completes 72.5\% versus 38.9\% for half duplex, revokes 96/96
edits within 500\,ms (half duplex: 0/96), and cuts the median edit-to-zero
command from 2422\,ms to 4\,ms. \textbf{Certificates turn jams into
successes}: full ForceDuplex recovers \FdBaseJam\ jammed insertions that
every other configuration fails, completes 44/48 soft placements (admittance:
5/48) and 48/48 large-offset insertions (admittance: 35/48). Overall it
reaches \FdBaseRate\ (\FdBaseSuccess), $+$\FdBaseDelta\ points over the
admittance baseline with paired interval \FdBaseInterval, while lowering
P95 peak force from 15.4 to 11.96\,N relative to free-space control. The
pointer head answers 1,040/1,040 requests within 80\,ms (P95
\FdBaseHeadP\,ms), and in contact edits the median input-to-revocation and
input-to-braking times are 3\,ms and 15\,ms.

\para{Stress.} We further ran \FdStressRuns\ episodes over three task
seeds with Wi-Fi jitter (\FdJitter\,ms), sustained occlusion, force drift
and contact-time edits. Full ForceDuplex keeps 140/144 completions under
sustained occlusion and 144/144 under contact-time edits (median revoke
\FdContactRevoke\,ms, brake \FdContactBrake\,ms), and improves on
admittance by $+$\FdStressDelta\ points \FdStressDeltaCI. Under heavy link
jitter, every configuration degrades; leases correctly stop motion when
renewals stop arriving (\FdWifiStops\ watchdog stops), which identifies
renewal transport, not the policy, as the next engineering bottleneck.

\begin{table}[t]
\centering
\caption{Pointer head: zero-shot action selection on 552 scenes with held-out
object names and instruction templates (mean of 3 seeds).}
\label{tab:pointer}
\footnotesize
\setlength{\tabcolsep}{3pt}
\begin{tabular}{@{}lrrrr@{}}
\toprule
Force representation $\cdot$ read-out & Seen & Unseen & Handover F1 & P95 (ms)\\
\midrule
No force $\cdot$ dot        & 40.00 & 40.00 & 0.000 & --\\
Text wrench $\cdot$ dot     & 98.99 & 96.80 & 0.987 & --\\
Overlay proxy $\cdot$ dot   & 99.86 & 98.02 & 0.997 & --\\
Temporal gate $\cdot$ dot   & 99.96 & 97.31 & \textbf{0.999} & 57.88\\
Temporal gate $\cdot$ cross-attn & \textbf{99.98} & 97.78 & 0.998 & 57.98\\
\bottomrule
\end{tabular}\par\smallskip
\begin{minipage}{0.97\linewidth}\scriptsize
Unseen holds out 12 object names and 6 templates; $K$ varies from 6 to 28.
Accuracy is exact action identity per scene. Without force input the
best achievable accuracy on this paired design is 40\%.
\end{minipage}
\end{table}

\subsection{Abstract actions bind to unseen scenes}
Table~\ref{tab:pointer} evaluates the pointer head offline. Training uses
recorded dual-view exposures with programmatic contact conditions; test
scenes hold out object names \emph{and} phrasings. Without force, the head
cannot distinguish \emph{continue}, \emph{handover} and \emph{retract} on
identical images (40\% ceiling). With any force representation it exceeds
96.8\% zero-shot; the temporal gate gives the best handover F1 (0.9988) with
8 false positives in 4,968 negatives, and cross-attention the best seen
accuracy. End-to-end latency, including the backbone, stays below 58\,ms
P95---well within the 80\,ms budget required for full-duplex control. Errors
are dominated by same-object phase confusions (151 of 184 for
cross-attention); wrong-object selections are rare (19 of 8,280).

\subsection{In-generation interleaving with a live agent}
In the configuration of Fig.~\ref{fig:teaser} a frozen backbone, a vision
process and a 125\,Hz single-writer physics process run concurrently for
three fixtures (carry, wipe, insert).
\begin{itemize}
\item \emph{Redirect while carrying.} ``Right disc, gently'' arrives while
the block is held; the patched goal is adopted 168\,ms later, the target is
20\,mm away and the final placement error is 2.05\,mm.
\item \emph{Two utterances, one decoding.} ``Halve the pressure'' is
submitted at tick 652; ``wipe back'' is injected once the first field is
emitted and completes \emph{inside} the active cache. The stroke reverses at
tick 682 and the merged goal (reverse, 2\,N) holds from tick 686;
submit-to-adopt latencies are 162 and 271\,ms, with a minimum 2.01\,N during
the transition.
\item \emph{Force history as a referent.} With seven surface regions, the
history query selects the region of lowest past load (1.84\,N, s.e.\
0.066\,N); ``only change direction'' keeps the region, ending 4.89\,mm from
its center. Mirroring the statistics flips the choice as expected.
\item \emph{Physical commitments.} With the socket displaced by 5\,mm, the
hybrid solver converges in three axes and inserts 16.01\,mm.
\item \emph{Control never waits.} Over 5,181 control ticks the median period
is 8\,ms, per-fixture P99 is 8.13--8.25\,ms and the maximum single control
computation is 3.73\,ms; 9 of 11 inputs are first applied within 300\,ms.
\end{itemize}

\subsection{Physical UR5 deployment}
ForceDuplex runs on a UR5 with a wrist six-axis force/torque sensor, a
Robotiq 2F gripper, a side RGB-D camera and a wrist RGB-D camera. A PC with
the RTX~4090 hosts the backbone and policy; a second host owns the sensors
and a native C++ RTDE loop that is the single writer to a resident
controller script on the CB3 cabinet. The two hosts communicate over 5\,GHz
Wi-Fi tuned to a link-check P95 of about 9.8\,ms. Live grounding,
optical-flow tracking, dual-ray triangulation and wrist depth back-projection
bind open-vocabulary phrases to metric targets; commitments carry versions
and 500\,ms leases, and the station applies the same contract as in
simulation. In supervised operation, the agent received a free-form Chinese
instruction naming an object it had never been trained on and a black
platform likewise absent from training, grounded both from the live views,
and completed the pick-and-place. The run exercised the full chain of
grounding, versioned commitments, lease renewal, gripper confirmation and
contact-aware lowering on hardware. Field logs also guided the design: they
showed how per-frame depth sampling inside a single box can masquerade as
target motion, which motivated anchoring verified targets during execution
and protecting grasp and release phases from transient perception.

\section{Discussion and Outlook}
ForceDuplex shows that full-duplex behavior for robots is primarily an
interface problem: once commitments are versioned, leased and scoped, and
once the contact layer can talk back in certificates, a frozen VLM can
steer a fast controller through edits, jams and history-referenced
corrections without blocking. The current study uses one checkpoint and
three simulation seeds; the pointer head is trained on programmatic contact
conditions, and our hardware evidence is a supervised deployment rather than
a statistical campaign. Large-scale physical evaluation of mid-motion edits and contact recovery on
hardware is the natural next step.

\section{Conclusion}
We introduced ForceDuplex, a full-duplex force-aware robot agent that
listens, feels and revises while acting. Its contract, in-generation
interleaving, goal patches, compile-once pointer actions and bidirectional
certificates together yield 4\,ms revocation, certificate-driven jam
recovery and zero-shot action binding in simulation, and open-vocabulary
pick-and-place of unseen objects on a physical UR5.


\end{document}